\documentclass[journal,twoside]{IEEEtran}

\usepackage{xcolor,soul,framed,mathrsfs} 
\usepackage{cite}

\colorlet{shadecolor}{yellow}
\usepackage[pdftex]{graphicx}
\graphicspath{{../pdf/}{../jpeg/}}
\DeclareGraphicsExtensions{.pdf,.jpeg,.png}

\usepackage[cmex10]{amsmath}
\usepackage{array}
\usepackage{mdwmath}
\usepackage{mdwtab}
\usepackage{eqparbox}
\usepackage{url}
\usepackage{blindtext}
\usepackage{amssymb}
\usepackage{amsmath}
\usepackage{makecell}
\usepackage{multirow}
\usepackage{tablefootnote}
\usepackage{threeparttable}
\usepackage[linesnumbered,ruled,vlined]{algorithm2e}
\usepackage{hyperref}
\usepackage{subcaption}
\usepackage{adjustbox}
\usepackage{booktabs}

\usepackage{amsthm}
\newcommand{\tablemaplabel}[1]{\textbf{\fontsize{8.4pt}{9.5pt}\selectfont #1}}
\newcommand{\optcell}[1]{\colorbox[rgb]{0.82,0.90,0.97}{\makebox[3.8em][c]{\strut #1}}}
\newcommand{\noodcell}[1]{\colorbox[rgb]{0.8,0.8,0.8}{\makebox[3.8em][c]{\strut #1}}}

\usepackage{caption}
\begin{document}
\bstctlcite{IEEEexample:BSTcontrol}

\title{Lifelong Geometric Optimization of Roadmap Networks Accounting for Multi-Robot Motion Interference and Varying OD Demand}

\author{
    Zhe~Liu,
    Bo~Cao,
    Hesheng~Wang
}

\markboth{}%
{}

\maketitle

\begin{abstract}
Multi-robot systems are widely deployed across real-world automation applications, where efficient fleet coordination relies on predefined graph-structured roadmap networks. However, existing roadmap design methods largely depend on expert heuristics or graph-theoretic connectivity, with limited consideration of inter-robot motion interactions that induce congestion and constrain planning performance. Moreover, in lifelong fleet operation, neglecting spatiotemporally varying origin--destination (OD) demand misaligns static road capacity with shifting traffic flows, intensifying bottlenecks in busy regions. To address these challenges, we formulate a geometric optimization framework that models potential motion conflicts over motion primitives via an interference graph and embeds OD demand to prioritize high-load corridors. Under strict topology and kinematic constraints, we develop two complementary solvers that refine route geometry iteratively, targeting computational efficiency and solution quality, respectively. Industrial warehouse deployments confirm substantial reductions in motion conflicts and significant gains in system throughput.
\end{abstract}

\def\abstractname{Note to Practitioners}
\begin{abstract}
In multi-robot systems, congestion is usually handled via path planning on a fixed, manually designed roadmap. However, coordination algorithms cannot fully compensate for roadmaps that induce frequent motion conflicts or fail to match uneven task workloads across the facility. This work provides a topology-preserving method that iteratively refines an existing roadmap given robot kinematics and OD demand, identifying conflict-prone interactions and adjusting waypoint locations and route geometry. Two complementary solvers target fast engineering iteration and higher roadmap quality, respectively, and can be re-invoked as task distributions shift across operational periods. The refined roadmap integrates directly into existing planning and scheduling systems. Industrial warehouse validations confirm reduced motion conflicts and improved system throughput.
\end{abstract}


\IEEEpeerreviewmaketitle

\section{Introduction}

\begin{figure}[t]
    \centering
    \includegraphics[width=\columnwidth]{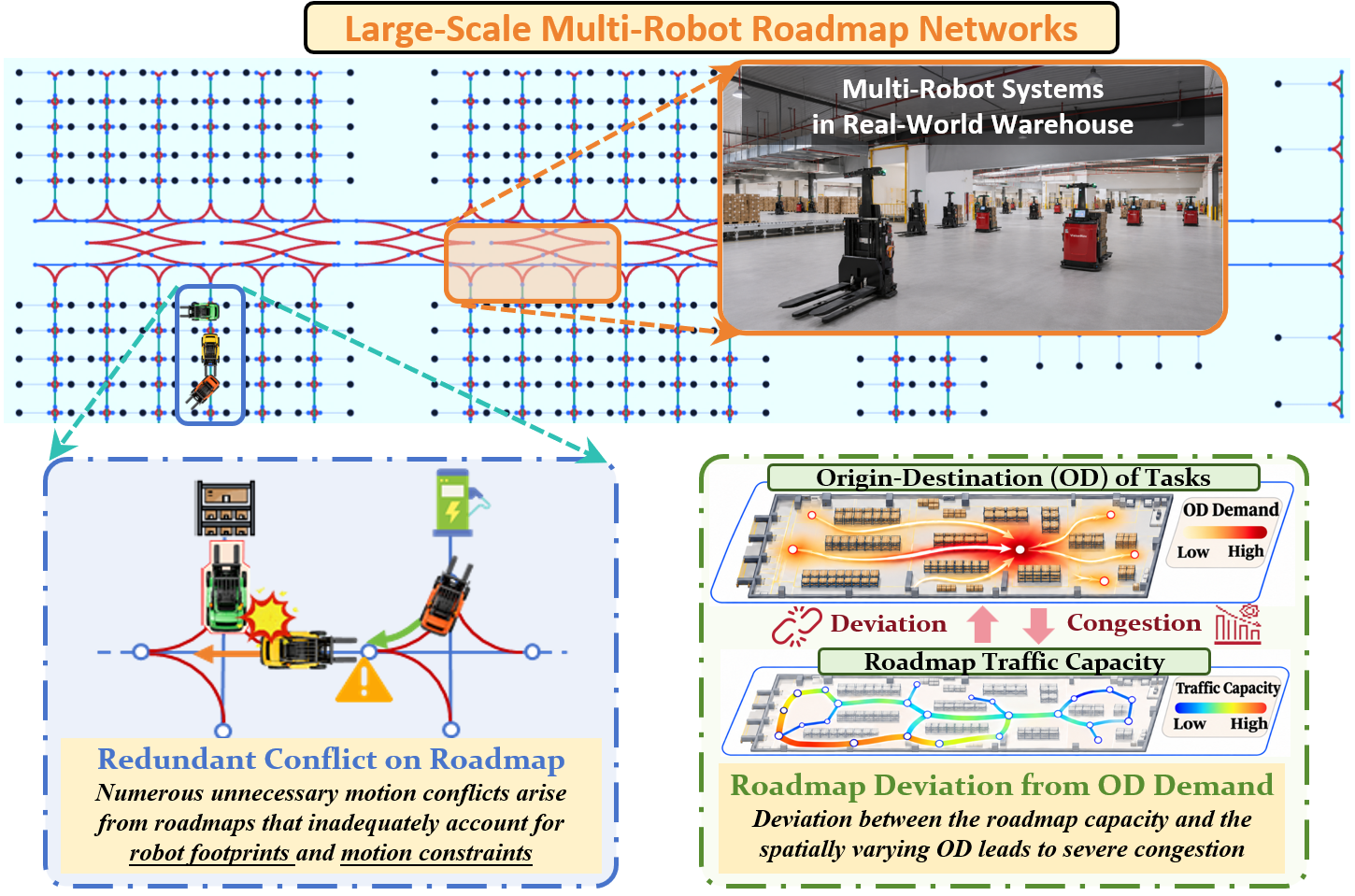}
    \caption{A typical manually designed roadmap network in industrial multi-robot systems (top). Bottom-left: poorly designed geometry that overlooks robot footprints and motion constraints induces avoidable conflicts despite available free space. Bottom-right: mismatch between roadmap traffic capacity and uneven origin--destination (OD) task demand induces severe congestion.}
    \label{fig:scenario}
\end{figure}

\IEEEPARstart{L}{arge} fleets of robots are increasingly deployed in automated factories and warehouses~\cite{pratissoli2024traffic,han2026shuttle}. Sustained task releases bring robots into frequent motion interactions within shared workspaces, where the resulting congestion degrades system throughput. Multi-robot path planning typically relies on roadmap graphs to provide traversable routes for robots. Although the facility layout determines the available free space, the roadmap governs how robots access and utilize it: connectivity provides route alternatives, whereas route geometry affects travel distance, separation, and motion interactions. Planning and scheduling can resolve conflicts temporally but cannot provide spatial alternatives absent from the graph. Fig.~\ref{fig:scenario} illustrates two pervasive limitations of manual roadmap networks: suboptimal geometry that induces avoidable motion conflicts despite available free space, and a mismatch between static traffic capacity and uneven task demand. Studies of warehouse layouts and guidance graphs have shown that spatial and traffic organization directly affects congestion, throughput, and fleet scalability~\cite{layout,zhang2024guidance}. Structural roadmap optimization can also reduce inter-robot interactions that require further coordination during operation~\cite{rmg_interaction}.

Roadmap design and optimization still rely heavily on domain experts to reconcile facility layouts with operating experience~\cite{rmg_tase2024,rmg_interaction,rmg_continuous}. When roadmap design precedes multi-robot coordination planning, their interdependence is typically addressed through repeated local adjustments. Such manual modifications, including moving roadmap vertices or altering their connections, may relieve local congestion but can also change route costs and robot separation in neighboring regions, potentially shifting congestion elsewhere and leading to inconsistent system efficiency. Therefore, an explicit criterion relating roadmap geometry to multi-robot coordination requirements is needed to evaluate the effects of roadmap adjustments across the entire roadmap network.
In lifelong multi-robot systems, roadmap quality also depends on where tasks originate, where they terminate, and how frequently they occur. In real warehouses, such OD demand is spatiotemporally varying, concentrating heavy flows onto specific corridors that shift across operational periods. Even a connected roadmap with broad free-space coverage may expose these high-demand flows to severe motion interference when static traffic capacity is misaligned with workload distribution. Existing studies incorporate task demand into roadmap design~\cite{rmg_armo,rmg_tase2024}, but remain largely confined to connectivity adjustments on simple regular topologies. In this work, OD demand is embedded directly into interference modeling to weight local route importance, steering ongoing geometric adaptation toward heavily utilized regions.

We propose a geometric optimization framework for multi-robot roadmap networks that refines route geometry while preserving topology and kinematic feasibility. Specifically, we construct an interference graph $\mathcal{G}_I$ over motion primitives to model potential inter-robot conflicts via signed distance fields (SDFs)~\cite{ratliff2009chomp}, and embed OD demand into $\mathcal{G}_I$ to couple uneven task workloads with spatial motion interactions. Through two complementary solvers, the roadmap is refined step by step as global interference energy decreases.

The contributions of this work are summarized as follows:
\begin{itemize}
    \item To the best of our knowledge, we are the first to formulate a geometric optimization framework that jointly models inter-robot motion interference and varying OD demand to refine roadmap networks.
    \item We develop Joint Action Optimization with Topology-Preserving Projection (JAO-TP) for efficient explicit optimization, and a multi-agent reinforcement learning (MARL) solver, Primitive-Level Roadmap Optimization with MAPPO (PRO-MAPPO), for persistent exploration of the feasible space.
    \item We validate our methods across multiple real-world industrial warehouse scenarios, demonstrating substantial reductions in inter-robot motion conflicts and improved system throughput.
\end{itemize}

The remainder of this paper is organized as follows. Section~\ref{sec:related-work} reviews related work, and Section~\ref{sec:problem-formulation} formulates the problem. Section~\ref{sec:roadmap-modeling} develops JAO-TP, and Section~\ref{sec:mappo-optimization} presents PRO-MAPPO. Section~\ref{sec:evaluation} reports the experimental results, Section~\ref{sec:exp3} presents real-world warehouse deployments, and Section~\ref{sec:conclusion} concludes the paper.

\section{Related Work}
\label{sec:related-work}

\subsection{Roadmap Design and Optimization}

Existing roadmap construction methods include redundant-route generation based on simple geometric criteria~\cite{rmg_iros2014,rmg_itsc2021}, Voronoi graph construction with imaginary obstacles~\cite{rmg_voronoi2023}, and reaction--diffusion-based sampling~\cite{rmg_gsrm}, aiming to achieve broad workspace coverage and high graph connectivity. Although such designs provide additional routing alternatives, they give limited consideration to robot motion constraints and inter-robot interactions.
Several studies have further incorporated operational requirements of multi-robot systems into roadmap optimization. ARMO~\cite{rmg_armo} optimizes lane configurations subject to network-capacity constraints, while the method in~\cite{rmg_tase2024} heuristically updates roadmaps from fleet-level simulations. ODRM~\cite{odrm} adjusts vertex positions and edge directions according to sampled path costs to reduce average travel distance, whereas the approach in~\cite{rmg_interaction} uses artificial potential fields to repel vertices and mitigate robot congestion. However, these approaches either optimize abstract traffic flows primarily from the perspective of graph connectivity or characterize robot interactions only indirectly or qualitatively. Consequently, existing approaches cannot explicitly couple continuous inter-robot motion conflicts with varying OD workloads for topology-preserving geometric refinement.
Learning-based methods further incorporate motion-related information. For example, cooperative timed roadmaps (CTRMs) provide agent-specific, time-indexed routes~\cite{rmg_ctrm}, whereas avoidance-critical probabilistic roadmaps (ACPRM)~\cite{rmg_acprm} construct locally sparse roadmaps by identifying avoidance-critical regions. These methods, however, mainly build local roadmaps for specific planning objectives. In contrast, large robot fleets require roadmaps supporting repeated multi-query planning, limiting their applicability at scale.

\subsection{Multi-Agent Reinforcement Learning}
Centralized training with decentralized execution enables multiple agents to learn cooperatively from joint information while retaining decentralized decision making. Multi-agent deep deterministic policy gradient (MADDPG) employs centralized critics~\cite{lowe2017maddpg}, while multi-agent proximal policy optimization (MAPPO) provides an on-policy actor--critic framework that supports parameter sharing among agents~\cite{yu2022mappo}. Graph convolutional reinforcement learning represents agents as graph nodes and aggregates neighboring features through attention-based graph convolutions to capture inter-agent relationships~\cite{jiang2020dgn}.
These techniques motivate the design of PRO-MAPPO, in which motion primitives represented in the interference graph share a common policy. Roadmap and interaction features are jointly used to generate primitive-level actions, while a centralized critic evaluates the global roadmap state and guides policy-gradient updates.

\begin{figure*}[t]
    \centering
    \includegraphics[width=0.9\linewidth]{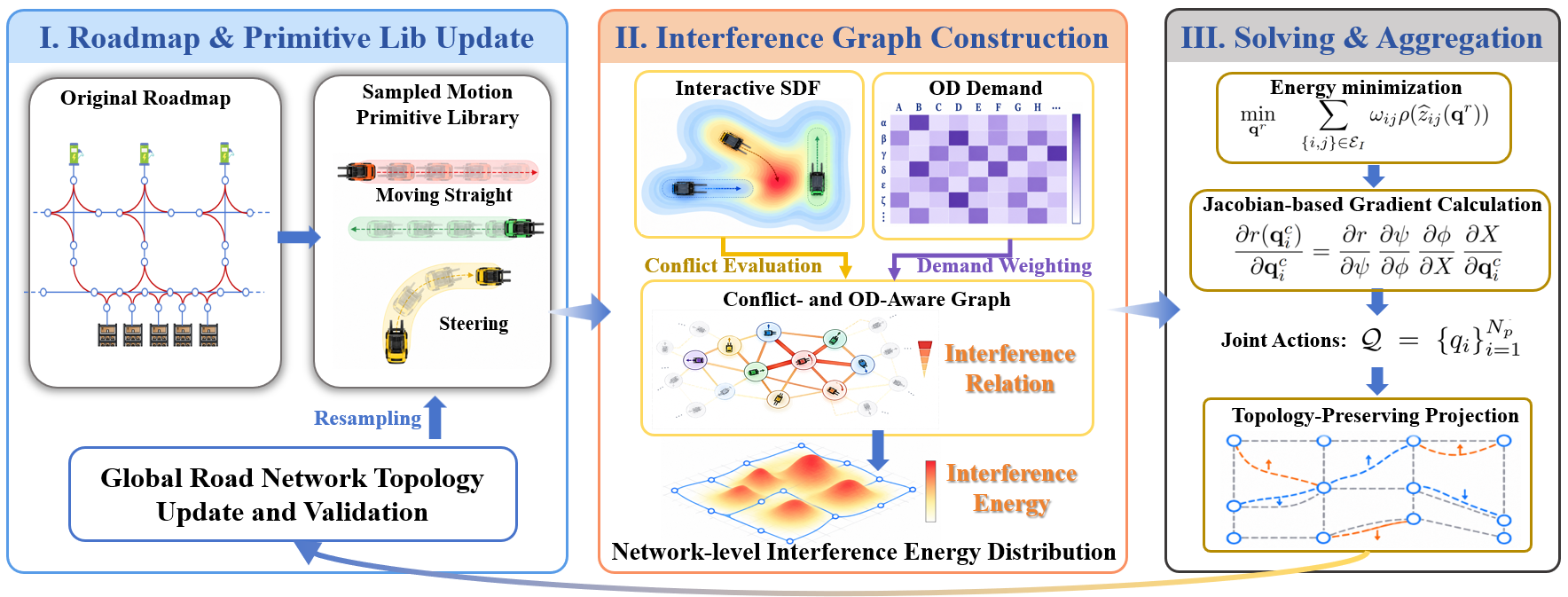}
    \caption{Overview of the proposed lifelong roadmap optimization framework. From left to right: maintenance and iterative updates of the roadmap structure and motion-primitive library; interference graph construction and energy analysis from inter-robot interactions and the OD matrix; and closed-loop incremental joint action optimization with topology-preserving projection.}
    \label{fig:framework}
\end{figure*}

\section{Problem Formulation}
\label{sec:problem-formulation}

 Let $G=(V,E)$ be a directed roadmap graph, where $V$ is the vertex set, $E=E_s\cup E_c$ is the edge set, and $\mathbf{x}_v\in\mathbb{R}^2$ denotes the position of $v\in V$. For an edge $e=(v,v')\in E$, let $\boldsymbol{\gamma}_e:[0,1]\rightarrow\mathbb{R}^2$ denote the directed route from $\mathbf{x}_v$ to $\mathbf{x}_{v'}$, parameterized by $u\in[0,1]$. Straight edges belong to $E_s$, while a curved edge $e\in E_c$ is represented by a rational quadratic B\'ezier curve
\begin{equation}
    \boldsymbol{\gamma}_e(u)=
    \frac{\sum_{k=0}^{2} B_k^2(u)w_{k,e}\mathbf{P}_{k,e}}
         {\sum_{k=0}^{2} B_k^2(u)w_{k,e}},
    \qquad e\in E_c,
    \label{eq:problem-bezier}
\end{equation}
where $B_k^2(u)=\binom{2}{k}(1-u)^{2-k}u^k$, $k\in\{0,1,2\}$, are the quadratic Bernstein basis functions, $\mathbf{P}_{k,e}\in\mathbb{R}^2$ are control points satisfying $\mathbf{P}_{0,e}=\mathbf{x}_v$ and $\mathbf{P}_{2,e}=\mathbf{x}_{v'}$, and $w_{k,e}>0$ are dimensionless curve weights.
Let $\mathcal{F}\subseteq\mathbb{R}^2$ denote the robot footprint in its body frame. For the supporting edge $e_i\in E$ of primitive $i$, $i=1,\ldots,N_p$, let $\mathcal{F}_i(u)$ denote the footprint placed along $\boldsymbol{\gamma}_{e_i}(u)$ with the admissible heading. The corresponding motion primitive is defined by its swept region
$
p_i=
\left\{
\mathbf{z}\in\mathbb{R}^2:
\exists u\in[0,1],\
\mathbf{z}\in\mathcal{F}_i(u)
\right\},
$
where $N_p$ is the number of primitives and $\mathbf{z}$ is expressed in roadmap coordinates.
Let $\mathcal{O},\mathcal{D}\subseteq V$ denote the origin and destination sets, and let $\boldsymbol{\Lambda}=[\lambda_{od}]\in\mathbb{R}_{\geq0}^{|\mathcal{O}|\times|\mathcal{D}|}$ denote the OD demand distribution across the network, where $\lambda_{od}$ is the demand weight from $o\in\mathcal{O}$ to $d\in\mathcal{D}$. Over lifelong multi-robot operation, $\boldsymbol{\Lambda}$ is spatially nonuniform and evolves dynamically with changing task patterns, guiding roadmap refinement through the pairwise interference weights.

Let $\mathcal{E}_{I}$ be the fixed set of unordered primitive pairs $\{i,j\}$, $1\leq i<j\leq N_p$, whose supporting edges $e_i$ and $e_j$ share no vertex. The resulting interference graph is $\mathcal{G}_I=(\mathcal{V}_I,\mathcal{E}_I)$, with $\mathcal{V}_I=\{1,\ldots,N_p\}$. Pairs whose supporting edges share a vertex are excluded to avoid treating the common-vertex geometry as an independent interference relation; their potentially inconsistent endpoint proposals are instead reconciled during roadmap refinement. Every interference relation in $\mathcal{G}_I$ therefore joins two primitives without a shared vertex, and all interference energies and overlap counts in this paper are evaluated over $\mathcal{E}_I$.
For each $\{i,j\}\in\mathcal{E}_I$, let $\mathcal{I}(p_i,p_j)\geq0$ denote the symmetric pairwise motion-interference energy constructed from the two directed interactions $i\rightarrow j$ and $j\rightarrow i$. Its OD-dependent weight $\omega_{ij}\geq1$ is computed from $G_0$ and the current $\boldsymbol{\Lambda}$, remaining fixed within a single refinement run while updating seamlessly as $\boldsymbol{\Lambda}$ evolves. The global interference energy of a roadmap is then given by
\begin{equation}
    \mathscr{E}(G;\boldsymbol{\Lambda})=
    \sum_{\{i,j\}\in\mathcal{E}_{I}}
    \omega_{ij}\mathcal{I}(p_i,p_j).
    \label{eq:problem-interference}
\end{equation}
We construct $\mathcal{I}(p_i,p_j)$ from SDF-based directed interference severities and derive $\omega_{ij}$ from OD-dependent route utilization in Sec.~\ref{sec:roadmap-modeling}.
Each primitive is associated with a unified action
${q_i}=
[t_{x,i},t_{y,i},\theta_i,c_i]^{\mathsf T}\in\mathbb{R}^{4}$,
where $(t_{x,i},t_{y,i})$ specifies planar translation, $\theta_i$ specifies rotation about the prescribed primitive reference, and $c_i$ is a dimensionless shape coordinate for a curved route. For $e_i\in E_c$, we define this coordinate from the updated middle rational B\'ezier weight as
$w_{1,e_i}^{+}=w_{1,e_i}\exp(c_i)$, or equivalently $c_i=\log\!\left(w_{1,e_i}^{+}/w_{1,e_i}\right)$. For $e_i\in E_s$, the shape coordinate $c_i$ is structurally inactive and fixed at $c_i=0$. {$\mathcal Q=\{q_i\}_{i=1}^{N_p}$ collects the primitive actions. Let $\mathcal T(G_0)$ denote the kinematically feasible set, i.e., the roadmaps that retain the vertex and edge identities and incidence of the initial roadmap $G_0$ and jointly satisfy the prescribed route-order, edge-geometry, curvature, and shared-vertex transition bounds for their endpoints and curve parameters. These bounds are fixed with respect to $G_0$ rather than the current iterate; they encode the robot kinematics and keep the optimized roadmap close to the original layout. We refer to them collectively as the kinematic constraints. Because interference energy is nonconvex and coupled with geometric constraints, large one-shot deformations readily violate feasibility; we therefore refine the roadmap iteratively through bounded updates. For each vertex, a closed local displacement set $\mathcal B_v(G_t)\subseteq\mathbb R^2$ limits per-step endpoint motion, while $\Pi_{\mathrm{top}}(G_t,\mathcal Q)$ aggregates endpoint proposals, projects displacements onto $\mathcal B_v(G_t)$, and reconstructs the edges, with full kinematic feasibility verified via membership in $\mathcal T(G_0)$. Given finite componentwise bounds $\underline q_i,\overline q_i\in\mathbb R^4$, the step-$t$ subproblem is}
{
\begin{equation}
\begin{aligned}
\mathcal Q^\star\in\operatorname*{arg\,min}_{\mathcal Q}\quad
&\mathscr E\!\left(\Pi_{\mathrm{top}}(G_t,\mathcal Q);\boldsymbol\Lambda\right)\\
\mathrm{s.t.}\quad
&\Pi_{\mathrm{top}}(G_t,\mathcal Q)\in\mathcal T(G_0),\\
&\underline q_i\leq q_i\leq\overline q_i,\quad i=1,\ldots,N_p.
\end{aligned}
\label{eq:problem-objective}
\end{equation}
}

The updated roadmap is $G_{t+1}=\Pi_{\mathrm{top}}(G_t,\mathcal{Q}^{\star})$.

\section{Iterative Two-Stage Roadmap Optimization}
\label{sec:roadmap-modeling}
This section presents JAO-TP, which performs explicit two-stage iterative refinement to reduce global interference energy under the OD demand distribution. Fig.~\ref{fig:framework} illustrates the proposed framework for lifelong roadmap optimization, which constructs an interference graph from a dynamically maintained motion primitive library to enable iterative geometric refinement. As summarized in Algorithm~\ref{alg:roadmap-iteration}, each iteration comprises two stages: (I) SDF-based interference modeling with OD demand embedding and joint action optimization, and (II) topology-preserving action projection for kinematically feasible roadmap updates. It is worth noting that PRO-MAPPO, presented in Sec.~\ref{sec:mappo-optimization}, also builds upon this interference model to characterize inter-agent interactions.

\begin{algorithm}[!t]
\small
\def\algcomm#1{\textcolor{blue}{\textit{#1}}}
\SetCommentSty{algcomm}
\SetKwComment{tcp}{}{}
\DontPrintSemicolon
\caption{One Round of Roadmap Optimization}
\label{alg:roadmap-iteration}
\KwIn{Feasible roadmap $G_t$; OD demand $\boldsymbol\Lambda$; kinematically feasible set $\mathcal T(G_0)$}
\KwOut{Roadmap $G_{t+1}$.}
\tcp{Stage I: Multi-robot interference modeling and joint primitive-action computation}
Evaluate interference energy $\mathscr E(G_t;\boldsymbol\Lambda)$ via SDF modeling\;
$\mathcal Q^\star\leftarrow$ actions from local energy minimization \eqref{eq:method-bounded-lsp}\;
\tcp{Stage II: Action aggregation onto the roadmap network}
$G_{t+1}\leftarrow\Pi_{\mathrm{top}}(G_t,\mathcal Q^\star)$\;
\If{$G_{t+1}\notin\mathcal T(G_0)$}{
 $G_{t+1}\leftarrow G_t$\;
 \Return{$G_{t+1}$}\;
}
\If{$\mathscr E(G_{t+1};\boldsymbol\Lambda)\geq\mathscr E(G_t;\boldsymbol\Lambda)$}{
 $G_{t+1}\leftarrow G_t$\;
}
\Return{$G_{t+1}$}\;
\end{algorithm}

\subsection{SDF-Based Pairwise Interference Estimation}
\label{sec:sdf-interference}

For the target swept region $p_j$, its SDF $\phi_{p_j}:\mathbb{R}^{2}\to\mathbb{R}$ assigns each point $x$ its shortest distance to the boundary $\partial p_j$, with a negative sign inside $p_j$, zero on $\partial p_j$, and a positive sign outside $p_j$. Thus, $\phi_{p_j}(x)$ defines a length-valued signed clearance: negative values quantify penetration depth, whereas positive values quantify spatial separation. Following SDF-based motion-cost formulations \cite{ratliff2009chomp}, we evaluate this field over samples distributed across another primitive. Since a swept region contains no traversal-time information, the resulting measure characterizes potential spatial interference rather than the temporal occurrence of collisions.

The signed clearance function is defined as
\begin{equation}
\phi_{p_j}(x)=
\begin{cases}
-\operatorname{dist}(x,\partial p_j), & x\in\operatorname{int}(p_j),\\
0, & x\in\partial p_j,\\
\operatorname{dist}(x,\partial p_j), & x\notin p_j.
\end{cases}
\label{eq:method-signed-distance}
\end{equation}
At a locally smooth point with a unique closest boundary point, $\nabla\phi_{p_j}$ is the outward unit normal.

For a directed primitive interaction $i\rightarrow j$, we select $K_i$ sample points $X_{i,k}\in p_i$, $k=1,\ldots,K_i$, and evaluate $\phi_{p_j}$ at these locations. A guard distance $\tau_g>0$ is introduced to quantify the interference of near-contact configurations before the two swept regions overlap. The response function $\psi:\mathbb{R}\to\mathbb{R}_{\geq0}$ maps the signed clearance to an interference response:
\begin{equation}
\psi(\phi)=
\begin{cases}
0, & \phi\geq\tau_g,\\
\sqrt{\lambda_g}\,s_g\!\left(\dfrac{\phi}{\tau_g}\right),
    & 0\leq\phi<\tau_g,\\
\sqrt{\lambda_g}+\sqrt{\lambda_o}\,s_o\!\left(-\dfrac{\phi}{\tau_g}\right),
    & \phi<0.
\end{cases}
\label{eq:method-guard-penetration}
\end{equation}
The three branches respectively describe zero response beyond the guard distance, interference under near-contact configurations, and interference under penetration. The parameters $\lambda_g,\lambda_o>0$ determine the response amplitudes and thereby control the relative emphasis placed on near-contact and penetration states. Here, $s_g(u)=(1-u)^2(1+2u)$ for $u\in[0,1]$ and $s_o(u)=u^2/(1+u^2)$ for $u\in\mathbb{R}_{\geq0}$ are smooth shaping functions for the normalized guard-band clearance and penetration depth. Across the guard band, $s_g$ decreases smoothly from $s_g(0)=1$ to $s_g(1)=0$, whereas under penetration, $s_o$ increases from $s_o(0)=0$ and asymptotically approaches unity. Both profiles are continuously differentiable and satisfy $s_g'(0)=s_g'(1)=s_o'(0)=0$. These endpoint conditions match both the response values and their first derivatives across adjacent branches, making $\psi$ continuously differentiable at contact $\phi=0$ and at the guard boundary $\phi=\tau_g$.
Samples beyond the guard distance contribute neither interference energy nor local sensitivity. Within the guard band, the response varies continuously with clearance. This sample-based measure approximates the interaction between swept regions, with each directed evaluation accounting for both the spatial distribution of the source primitive and the clearance of its samples relative to the target primitive.

For a fixed roadmap, let $z_{i\rightarrow j}$ and $z_{j\rightarrow i}$ denote the two directional interference severities between motion primitives $p_i$ and $p_j$, and let $z_{ij}$ denote their symmetric pairwise severity. The two directional evaluations are combined as
\begin{equation}
\begin{aligned}
z_{i\rightarrow j}
&=
\frac{1}{2K_i}\sum_{k=1}^{K_i}
\psi\!\left(\phi_{p_j}(X_{i,k})\right)^{2},\\
z_{ij}
&=
z_{i\rightarrow j}+z_{j\rightarrow i}.
\end{aligned}
\label{eq:method-directed-severity}
\end{equation}
The factor $1/K_i$ averages over the source samples, preventing the interference severity from scaling directly with the number of samples. Its numerical value nevertheless remains dependent on the sampling distribution and resolution.

Directly summing the resulting interference severities does not adequately capture the relationship between primitive overlap and the achievable reduction in interference energy. In particular, a small number of severe overlaps may dominate the overall objective, even though such primitive pairs may have limited room for elimination under feasible roadmap deformations. To mitigate this imbalance, we define the marginal influence function as $\chi(z)=\chi_{\min}+(\chi_{\max}-\chi_{\min})\sigma/(\sigma+z)$, where $0<\chi_{\min}<\chi_{\max}$ and $\sigma>0$. Integrating this influence function yields the robust pairwise interference energy
\begin{equation}
\begin{aligned}
\rho(z)
&=\int_{0}^{z}\chi(\zeta)\,\mathrm{d}\zeta\\
&=\chi_{\min}z+(\chi_{\max}-\chi_{\min})\sigma
  \log\!\left(1+\frac{z}{\sigma}\right).
\end{aligned}
\label{eq:method-robust-energy}
\end{equation}
Because $\chi$ decreases with $z$, an equal reduction in interference severity receives greater marginal value when the interaction is relatively mild. The scale parameter $\sigma$ controls the strength of this preference, while $\chi_{\min}>0$ preserves sensitivity to severe overlaps. The practically attainable reduction also depends on the geometric sensitivity of the primitive pair and the feasibility of the corresponding roadmap deformation. Since $\chi$ is positive and monotonically decreasing, $\rho$ is monotonically increasing and concave. Consequently, its tangent provides a global upper bound, a property used later to hold the pairwise influence fixed during residual differentiation.

\subsection{Varying OD-Demand Embedding on the Roadmap}
\label{sec:od-embedding}

In lifelong multi-robot operation, the OD distribution $\boldsymbol{\Lambda}$ is unevenly concentrated across the facility and evolves dynamically over time, shifting traffic intensity across corridors. Rather than redesigning the roadmap structure whenever demand changes, we embed $\boldsymbol{\Lambda}$ into path-statistical edge weights that continuously steer the optimization focus: analogous to edge betweenness centrality~\cite{brandes2008variants}, we accumulate contributions from multiple short candidate paths per OD pair. We exploit the suboptimal candidate set generated by Focal A$^{*}$~\cite{pearl1982semiadmissible} to propagate the influence of OD demand to nearby alternative routes. This is particularly relevant to multi-robot coordinated planning, where robots compete for route resources and therefore cannot always follow their individually shortest paths.
Specifically, for each pair $(o,d)$ with $\lambda_{od}>0$, Focal A$^{*}$ search is employed with a suboptimality factor $\varepsilon_A$ to obtain demand-relevant candidate paths. For a search node $\nu$, let $g(\nu)$ denote the accumulated route length, $h(\nu)$ an admissible estimate of the remaining route length, and $f(\nu)=g(\nu)+h(\nu)$. Expansion candidates are selected from
$
\operatorname{FOCAL}_{od}=
\left\{
\nu\in\operatorname{OPEN}_{od}:
f(\nu)\leq\varepsilon_A f_{\min,od}
\right\}
$, where $f_{\min,od}$ is the minimum $f$-value in the current open list, and $\varepsilon_A\geq1$ controls the admissible suboptimality range of the search. For each pair, at most $K$ distinct returned paths are retained and denoted by $\mathcal{K}_{od}=\{\pi_{od}^{(r)}\}_{r=1}^{K_{od}}$, where $K_{od}\leq K$. Let $\ell_{od}^{(r)}$ denote the length of path $\pi_{od}^{(r)}$. When $K_{od}>0$, the returned paths are ordered such that $\ell_{od}^{(1)}\leq\cdots\leq\ell_{od}^{(K_{od})}$. The Focal search bound alone does not guarantee an exact enumeration of the $K$ shortest paths. Nevertheless, the resulting suboptimal path set captures multiple plausible route choices and thereby projects the OD demand matrix onto the roadmap graph as a representative robot traffic flow pattern.

Each returned path contributes to the edge loads through a factor that decays with its excess length over the shortest returned path,
$\kappa_{od}^{(r)}=\exp\!\left[-\left(\ell_{od}^{(r)}-\ell_{od}^{(1)}\right)/\tau_{\ell}\right]$,
where $\tau_{\ell}>0$ is a length-scale temperature. A small $\tau_{\ell}$ concentrates the contribution on the shortest returned path, whereas a large $\tau_{\ell}$ spreads it more evenly over the alternatives. Since $\ell_{od}^{(r)}\geq\ell_{od}^{(1)}$, we have $\kappa_{od}^{(r)}\in(0,1]$. Accumulating these contributions over all OD pairs gives the edge-load score
\begin{equation}
b_e=
\sum_{o\in\mathcal O}
\sum_{d\in\mathcal D}
\lambda_{od}
\sum_{r=1}^{K_{od}}
\kappa_{od}^{(r)}
\,\mathbf{1}\!\left[e\in\pi_{od}^{(r)}\right],
\label{eq:method-edge-load}
\end{equation}
where the indicator $\mathbf{1}[\cdot]$ selects the returned paths that contain edge $e$. The score $b_e$ thus measures how strongly edge $e$ participates in the demand-relevant candidate routes. Edges not traversed by any returned path are assigned the minimum positive load among the traversed edges, i.e., $b_e\leftarrow\min_{e'\in E:\,b_{e'}>0}b_{e'}$ for any $e$ with $b_e=0$. The loads are then normalized as $U_e=b_e/\max_{e'\in E}b_{e'}$. Because $\lambda_{od}\geq0$ and $\kappa_{od}^{(r)}>0$, every load is positive after this assignment, so $U_e\in(0,1]$, with $U_e=1$ attained by the most heavily loaded edge. For a primitive pair in the interference graph $\mathcal{G}_I$, the pair utilization is $U_{ij}=\max(U_{e_i},U_{e_j})\in(0,1]$. The corresponding symmetric OD-demand weight is defined as
\begin{equation}
\omega_{ij}
=
1+\lambda_F[U_{ij}-F_{\min}]_+,
\label{eq:method-pair-flow-weight}
\end{equation}
where $[x]_+=\max(0,x)$, $F_{\min}\in[0,1)$ is the utilization threshold, and $\lambda_F\geq0$ is the demand-emphasis gain. Pairs with $U_{ij}\leq F_{\min}$ keep the unit weight, and above the threshold the weight grows linearly with $U_{ij}$. The strict bound $F_{\min}<1$ ensures that, for $\lambda_F>0$, interactions on the most heavily loaded edge always receive a weight larger than one. Through the maximum operator, a pair is emphasized whenever either of its primitives lies on a highly utilized edge, while the unit baseline keeps interactions on lightly used routes represented in the global energy model.

Within each optimization run, the OD embedding is evaluated on $G_0$ under the current $\boldsymbol{\Lambda}$ and held fixed to keep the objective smooth and free of routing discontinuities; fixed $\omega_{ij}$ then scales the pairwise gradient coefficients, biasing geometric updates toward heavily loaded corridors while retaining baseline conflict protection elsewhere. As $\boldsymbol{\Lambda}$ evolves over lifelong operation, only the demand embedding ($b_e$, $U_e$, and $\omega_{ij}$) needs to be refreshed---while the interference graph $\mathcal{G}_I$, geometric parameterization, and $G_0$-anchored feasible set $\mathcal{T}(G_0)$ remain invariant---allowing the same iterative pipeline to continuously realign roadmap geometry with changing traffic flows without cumulative geometric drift or topological disruption (Sec.~\ref{sec:exp3}).

Based on this embedding and the interference severities defined in \eqref{eq:method-directed-severity}, the global optimization objective for a given roadmap can be written explicitly as
\begin{equation}
\begin{aligned}
\mathscr{E}(G;\boldsymbol{\Lambda})
=
\sum_{\{i,j\}\in\mathcal{E}_{I}}
\omega_{ij}\,
\rho\!\Bigg(
&\frac{1}{2K_i}
\sum_{k=1}^{K_i}
\psi\!\left(
\phi_{p_j}(X_{i,k})
\right)^{2}\\
+{}&
\frac{1}{2K_j}
\sum_{\ell=1}^{K_j}
\psi\!\left(
\phi_{p_i}(X_{j,\ell})
\right)^{2}
\Bigg).
\end{aligned}
\label{eq:method-global-objective}
\end{equation}
The terms inside $\rho$ quantify the geometric interference between the motion primitives, while the OD-demand weight $\omega_{ij}$ determines the contribution of each primitive pair to the aggregate interference energy. In Sec.~\ref{sec:joint-optimization}, the joint optimization explicitly establishes the dependence of this energy on the candidate primitive actions and derives their joint update through local approximations.

\subsection{Interference-Sensitivity Joint Action Optimization}
\label{sec:joint-optimization}

Each primitive action $q_i$ contains translation, rotation, and, when applicable, a shape coordinate. The shape coordinate of a straight primitive is fixed at zero and is therefore excluded from the optimization variables. This eliminates substantial redundant computation in road networks composed predominantly of straight edges. The remaining active coordinates form $\mathbf q^{c}_i\in\mathbb{R}^{n_i}$, where $n_i=4$ for a curved primitive and $n_i=3$ for a straight primitive. Concatenating these blocks in order gives the stacked variable $\mathbf q^{r}\in\mathbb{R}^{N}$, with $N=\sum_i n_i$. The indexed collection $\mathcal Q=\{q_i\}$ retains primitive identities for aggregation, whereas $\mathbf q^{r}$ provides the single variable required by the residual model.

The fixed primitive ordering identifies each stacked active action $\mathbf q^r$ with its collection $\mathcal Q$ by restoring the inactive zero coordinates. Let $\widehat z_{ij}(\mathbf q^r)$ denote the pair severity on the reconstructed roadmap $\Pi_{\mathrm{top}}(G_t,\mathcal Q)$. The problem is
\begin{equation}
\begin{aligned}
\min_{\mathbf q^r}\quad
&\sum_{\{i,j\}\in\mathcal E_I}\omega_{ij}\rho\!\left(\widehat z_{ij}(\mathbf q^r)\right)\\
\mathrm{s.t.}\quad
&\Pi_{\mathrm{top}}(G_t,\mathcal Q)\in\mathcal T(G_0),\\
&\underline{\mathbf q}^{c}_i\leq\mathbf q^{c}_i\leq\overline{\mathbf q}^{c}_i,
\quad i=1,\ldots,N_p.
\end{aligned}
\label{eq:method-bounded-objective}
\end{equation}
The first constraint imposes the kinematic constraints on the reconstructed roadmap; the second bounds the primitive actions to keep their effects within the range permitted by \(\mathcal{T}(G_0)\) at each iteration.

Let $p_i(\mathbf q^{c}_i;G_t)$ denote the swept region generated by primitive $i$ and let $X_{i,k}(\mathbf q^{c}_i;G_t)$ be its $k$-th sample on the current roadmap state $G_t$. The zero action recovers the current primitive, so $p_i(0;G_t)=p_i(G_t)$ and $X_{i,k}(0;G_t)=X_{i,k}$. For the directed interaction $i\rightarrow j$, the target geometry is held at its current value while the source samples move with the action, yielding
$\phi_{i\!\rightarrow\!j,k}:=\phi_{p_j(G_t)}\!\left(X_{i,k}(\mathbf q^{c}_i;G_t)\right).$
Then the corresponding directed and symmetric severities are
\begin{equation}
\begin{aligned}
z_{i\!\rightarrow\!j}(\mathbf q^{c}_i)
&=\frac{1}{2K_i}\sum_{k=1}^{K_i}
\psi\!\left(\phi_{i\!\rightarrow\!j,k}\right)^2,\\
z_{ij}(\mathbf q^{c}_i,\mathbf q^{c}_j)
&=z_{i\!\rightarrow\!j}(\mathbf q^{c}_i)
 +z_{j\!\rightarrow\!i}(\mathbf q^{c}_j).
\end{aligned}
\label{eq:method-action-severity}
\end{equation}
Thus, each directed term depends on the action of its source primitive, while the pair severity combines both directions. The local interference energy is then
\begin{equation}
\mathscr{E}_t^{\mathrm{loc}}(\mathbf q^{r})=
\sum_{\{i,j\}\in\mathcal{E}_{I}}
\omega_{ij}\rho\!\left(
z_{ij}(\mathbf q^{c}_i,\mathbf q^{c}_j)
\right),
\label{eq:method-action-energy}
\end{equation}
where
\(
\mathscr{E}_t^{\mathrm{loc}}(0)
=
\mathscr{E}(G_t;\boldsymbol\Lambda)
\). The local Jacobian gradient defines the pre-projection action model used to compute the joint primitive actions, whereas the reconstructed candidate roadmap is evaluated using the global objective in \eqref{eq:method-bounded-objective}.
Since $\rho'(z)=\chi(z)$, let $\bar\mu_{ij,t}=\omega_{ij}\chi(z_{ij})$ and define the weighted directed residual $r_{i\!\rightarrow\!j,k}(\mathbf q^{c}_i)=\sqrt{\bar\mu_{ij,t}/K_i}\,\psi(\phi_{i\!\rightarrow\!j,k})$. The pair then satisfies
\begin{equation}
\frac12\left(
\sum_{k=1}^{K_i}r_{i\!\rightarrow\!j,k}^{2}
+\sum_{\ell=1}^{K_j}r_{j\!\rightarrow\!i,\ell}^{2}
\right)
=\bar\mu_{ij,t}\,
z_{ij}(\mathbf q^{c}_i,\mathbf q^{c}_j),
\label{eq:method-residual-energy-identity}
\end{equation}
converting the local model into a weighted residual objective while preserving both sampling directions.

The residual sensitivity follows the action-to-clearance chain, propagating gradients from the primitive action to the energy residual. On a locally smooth SDF branch with a unique closest boundary point, the residual Jacobian is given by
\begin{equation}
\begin{aligned}
J_{i\!\rightarrow\!j,k}(\mathbf q^{c}_i)
&:=\frac{\partial r_{i\!\rightarrow\!j,k}(\mathbf q^{c}_i)}{\partial\mathbf q^{c}_i}\\
&=\frac{\partial r_{i\!\rightarrow\!j,k}}{\partial\psi}\,
  \frac{\partial\psi}{\partial\phi}\,
  \frac{\partial\phi}{\partial X}\,
  \frac{\partial X_{i,k}}{\partial\mathbf q^{c}_i}\\
&=\sqrt{\frac{\bar\mu_{ij,t}}{K_i}}\,\psi'\!\left(\phi_{i\!\rightarrow\!j,k}\right)
  \frac{\partial\phi\!\left(X_{i,k}(\mathbf q^{c}_i;G_t)\right)}{\partial X}
  \frac{\partial X_{i,k}}{\partial\mathbf q^{c}_i},
\end{aligned}
\label{eq:method-residual-jacobian}
\end{equation}
where the local point Jacobian with respect to the primitive action is
\begin{equation}
\mathcal J_{i,k}=\left.\frac{\partial X_{i,k}}{\partial q_i}\right|_0
=\begin{bmatrix}
1&0&-(y_{i,k}-h_{y,i})&d^c_{x,i,k}\\
0&1&x_{i,k}-h_{x,i}&d^c_{y,i,k}
\end{bmatrix}.
\label{eq:method-point-jacobian}
\end{equation}
Here $\mathbf h_i$ is the rotation reference, i.e., the geometric center of motion primitive \(i\), and $\mathbf d^c_{i,k}$ is the sample displacement induced by the shape coordinate. The shape column is inactive for a straight primitive. After retaining only the active columns, the primitive Jacobian blocks are embedded into the stacked action space and assembled into the residual Jacobian, excluding the inactive coordinates.

Stacking all directed residuals into $r(\mathbf q^{r})$ and setting $r_t=r(0)$ with stacked Jacobian $J_t$, the first-order approximation $r(\mathbf q^{r})\simeq r_t+J_t\mathbf q^{r}$ yields a local quadratic model of $\mathscr E_t^{\mathrm{loc}}$:
\[
m_t(\mathbf q^{r})=C_t+\frac12
\left\|r_t+J_t\mathbf q^{r}\right\|_2^2,
\quad
C_t=\mathscr E_t^{\mathrm{loc}}(0)-\frac12\|r_t\|_2^2.
\]

To make the action coordinates numerically comparable, introduce a positive diagonal scaling matrix $S$ and write $\mathbf q^{r}=S\xi$. The scaled bounded subproblem is
\begin{equation}
\xi_t^{\star}\in
\underset{\underline\xi\leq\xi\leq\overline\xi}
{\operatorname{arg\,min}}
\left[
\frac12\left\|r_t+J_tS\xi\right\|_2^2
+\frac{\lambda_m}{2}\|\xi\|_2^2
\right],
\label{eq:method-bounded-lsp}
\end{equation}
where $\lambda_m\geq0$ weights the action regularization. For $\lambda_m>0$, the Hessian is positive definite since every nonzero $\xi\in\mathbb R^N$ satisfies
\[
\begin{aligned}
&\xi^{\mathsf T}\!\left(S^{\mathsf T}J_t^{\mathsf T}J_tS+\lambda_m I\right)\xi\\
&\qquad=\|J_tS\xi\|_2^2+\lambda_m\|\xi\|_2^2 \geq \lambda_m\|\xi\|_2^2>0.
\end{aligned}
\]
The objective in \eqref{eq:method-bounded-lsp} is therefore strongly convex with modulus at least $\lambda_m$. On a nonempty action box with finite bounds, continuity guarantees the existence of a minimizer, and strong convexity guarantees its uniqueness.
The regularizer penalizes action directions that the linearized residual cannot distinguish, determining a unique joint proposal even when $J_tS$ is rank deficient. The resulting proposal $\mathbf q_t^{r,\star}=S\xi_t^{\star}$ is mapped back to the indexed collection $\mathcal Q^\star$ and passed to the topology-preserving projection. For the roadmap problem in \eqref{eq:method-bounded-objective}, this solution supplies a joint action proposal.

\subsection{Topology-Preserving Action-to-Roadmap Projection}
\label{sec:topology-projection}

For a joint action collection $\mathcal Q$ over all motion primitives on
the current roadmap $G_t$, shared vertices may receive conflicting position
proposals from different primitives. We use the projection operator
$\Pi_{\mathrm{top}}(G_t,\mathcal Q)$ to coordinate these proposals and update
the roadmap while satisfying its structural and robot kinematic constraints.

Let $\partial e_i$ denote the endpoint set of the supporting edge $e_i$. Define
the incident-primitive index set by
\[
\mathcal M_v=\{i\in\{1,\ldots,N_p\}:v\in\partial e_i\}.
\]
Primitive $i\in\mathcal M_v$ proposes the vertex
position update $\widehat{\mathbf x}_v^{(i)}=T_i(\mathbf x_v;\mathbf q_i^c)$,
where
\[
\begin{aligned}
T_i(\mathbf x_v;\mathbf q_i^c)
&=\mathbf h_i+R(\theta_i)(\mathbf x_v-\mathbf h_i)\\
&\quad+[t_{x,i},t_{y,i}]^{\mathsf T}.
\end{aligned}
\]
Here, $R(\theta_i)$ is the planar rotation matrix, and $t_{x,i}$ and
$t_{y,i}$ are the translation components of $q_i$. The corresponding
point sensitivity is given by \eqref{eq:method-point-jacobian}.

For primitives incident to the same vertex, we use a demand-prioritized leader--follower
scheme: ranking $\mathcal M_v$ by descending utilization $U_{e_i}$, we select the
highest-demand primitive as leader $i_v^{\mathrm L}$ so high-load corridors
dominate shared-vertex arbitration while follower proposals fine-tune the target position. With
$\alpha_{\mathrm L}>\alpha_{\mathrm F}>0$, the target position is aggregated
as
\begin{equation}
\widetilde{\mathbf{x}}_v=
\frac{\alpha_{\mathrm L}\widehat{\mathbf{x}}_{v}^{(i_v^{\mathrm L})}
+\alpha_{\mathrm F}\displaystyle\sum_{i\in\mathcal M_v\setminus\{i_v^{\mathrm L}\}}
\widehat{\mathbf{x}}_{v}^{(i)}}
{\alpha_{\mathrm L}+\alpha_{\mathrm F}(|\mathcal M_v|-1)}.
\label{eq:method-leader-follower}
\end{equation}
For each curved edge $e\in E_c$, the shape coordinates $c_i$ of primitives supported on $e$ are aggregated into an edge shape proposal $\bar c_e$, which updates the middle B\'ezier weight after all vertex positions are fixed.

During action aggregation, the roadmap must remain in
$\mathcal T_{\mathcal C}(G_0)\equiv\mathcal T(G_0)$, the feasible roadmap set
specified by the prescribed constraint collection $\mathcal C$ relative to $G_0$. To preserve the initial roadmap's strong connectivity for
robot motion, this work imposes edge-curvature bounds and approximate
collinearity constraints on vertex chains. After each vertex-position or
curve-curvature update, all affected edges and vertex chains must remain
traversable.\footnote{Other
roadmap-geometry or robot-motion constraints may be included in $\mathcal C$
when their feasibility can be checked along an update. The same rule
truncates motion at the first feasibility boundary. All bounds are closed,
with positive lower limits on edge lengths and curve-tangent magnitudes.}
Let $\varkappa_e^+(u)$ denote the curvature of edge $e$ at
$u\in[0,1]$, and let $\mathcal C_{\mathrm{col}}\subseteq V^3$ denote the
set of prescribed ordered triples of consecutive vertices. Superscript $+$
denotes the updated geometry. The curvature bounds satisfy
$0\leq\varkappa_{\min}<\varkappa_{\max}$, and the angular tolerance is
$0\leq\theta_{\mathrm{col}}<\pi/2$. The following two conditions define the
roadmap structural constraints in this work:
\begin{itemize}
    \item \textit{Curvature constraint:} for every curved edge $e\in E_c$,
    \[
        \varkappa_{\min}
        \leq \max_{u\in[0,1]}\varkappa_e^+(u)
        \leq \varkappa_{\max}.
    \]
    \item \textit{Vertex-chain transition constraint:} for every prescribed
    triple $(v_1,v_2,v_3)\in\mathcal C_{\mathrm{col}}$,
    \[
        0\leq
        \angle\!\left(
        \mathbf x_{v_2}^+-\mathbf x_{v_1}^+,\,
        \mathbf x_{v_3}^+-\mathbf x_{v_2}^+
        \right)
        \leq\theta_{\mathrm{col}}.
    \]
\end{itemize}

Starting from a feasible roadmap $G_t$, we first update the vertex
positions and then the curve weights, processing both sets of variables
in a fixed input order. The updates under topological projection are
\[
\begin{aligned}
\mathbf x_v^+&=\mathbf x_v+\varpi_v(\widetilde{\mathbf x}_v-\mathbf x_v),\\
w_{1,e}^+&=w_{1,e}\exp(\varpi_e\bar c_e),
\end{aligned}
\]
where $\varpi_v,\varpi_e\in[0,1]$ are the maximum feasible execution
fractions that keep the entire update in $\mathcal T_{\mathcal C}(G_0)$.
Vertex displacements must also remain within
$\mathcal B_v(G_t)$.
For each trial update, we reconstruct the affected edges and check all
affected constraints using the already updated neighboring vertices. If the
candidate update remains feasible throughout, we execute it in full;
otherwise, the update stops at the first constraint boundary. Numerical
searches therefore approach the boundary from the feasible side. All
incident edges use the same projected endpoint, so vertex and edge
identities remain unchanged. The projection thus
preserves the roadmap topology and its geometric feasibility.

\section{Feasibility-Aware Primitive-Level MAPPO for Roadmap Optimization}
\label{sec:mappo-optimization}

\begin{figure}[t]
    \centering
    \includegraphics[width=0.9\columnwidth]{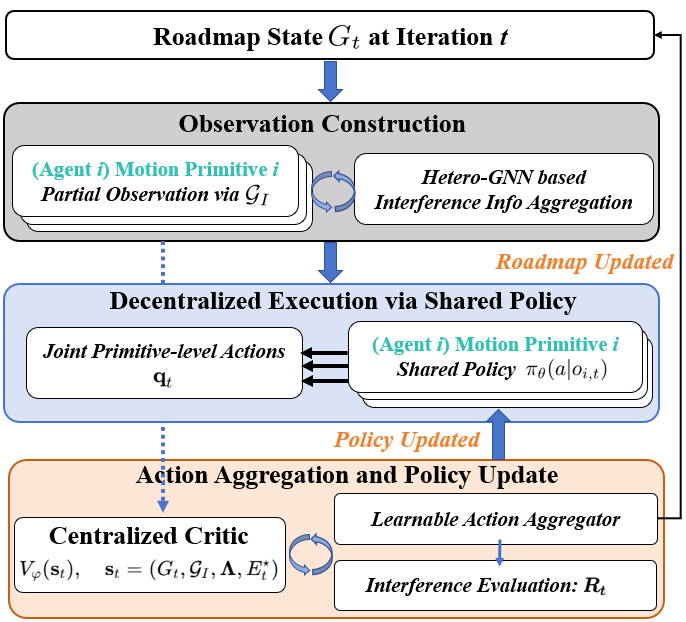}
    \caption{Primitive-level MAPPO method for persistent roadmap optimization. Observation construction encodes heterogeneous interference relations, decentralized execution with a shared primitive policy produces the joint actions, and action aggregation with an internal feasibility mask yields the next feasible roadmap. Interference evaluation and the centralized critic provide the reward and policy-update signals for the next iteration.}
    \label{fig:mappo}
\end{figure}

To overcome the saturation of local linearization and achieve deeper geometric refinement, this section develops the MARL-based PRO-MAPPO solver. As shown in Fig.~\ref{fig:mappo}, it maps primitive-level action learning directly to multi-step feasible roadmap transitions. Specifically, each motion primitive is modeled as an agent whose local observation is constructed from the relational structure of the interference graph. The agents learn a shared action policy, and their joint actions are aggregated through a learnable aggregator to update the roadmap. The actor policy and critic parameters are optimized using MAPPO. The exposition follows the same loop as Fig.~\ref{fig:mappo}: observation construction and decentralized shared-policy execution produce the joint primitive actions; action aggregation generates the feasible roadmap transition, supplying signals for policy updates; and interference evaluation provides the reward and feedback state for the next iteration.

\subsection{Relational Local Observations and Shared Primitive Policy}

At iteration $t$, each motion primitive observes its geometry and nearby interference on the realized roadmap $G_t$. For primitive $i$, let $\beta_i\in\{\mathrm F,\mathrm B,\mathrm T\}$ denote forward, backward, or turning motion, and define its interference neighborhood as $\mathcal N_i(G_t)=\{j:\{i,j\}\in\mathcal E_I,\ d_{ij}(G_t)\leq\tau_g\}$, where $d_{ij}(G_t)$ is the swept-region separation. Its node feature $\mathbf f_{i,t}$ concatenates the current primitive geometry, motion type, normalized utilization $U_{e_i}$, and previous bounded action. For $j\in\mathcal N_i(G_t)$, the edge feature $\mathbf e_{ij,t}=[z_{i\rightarrow j},z_{j\rightarrow i},\omega_{ij}]^{\mathsf T}$ contains the two directional interference responses and the OD influence weight.

The encoder first projects $\mathbf f_{i,t}$ into $\mathbf h_{i,t}^{(0)}$. At each layer $\ell=0,\ldots,L-1$, a relation-aware attention gate scores the pair $(i,j)$ from $\mathbf h_{i,t}^{(\ell)}$, $\mathbf h_{j,t}^{(\ell)}$, and $\mathbf e_{ij,t}$, normalizes the scores over $\mathcal N_i(G_t)$, and weights a motion-type-pair-specific transform of the neighbor state. The aggregated message is combined with the self state and passed through a type-conditioned nonlinear transform with a residual connection, giving $\mathbf h_{i,t}^{(\ell+1)}$. Thus, the final embedding $\mathbf h_{i,t}^{(L)}$ encodes both the primitive state and its local interference relations. Given $\mathbf o_{i,t}=[\mathbf f_{i,t}^{\mathsf T},(\mathbf h_{i,t}^{(L)})^{\mathsf T}]^{\mathsf T}$, the actor uses a shared multilayer perceptron (MLP) trunk with a motion-type-conditioned head, and $\pi_\theta(\cdot\mid\mathbf o_{i,t})$ outputs the active proposal $\mathbf q^c_{i,t}\in\mathbb R^{n_i}$; a componentwise logistic map enforces the JAO-TP bounds. Zero-padding inactive entries gives $q_{i,t}\in\mathbb R^4$ (with $c_{i,t}=0$ for straight primitives). Stacking all padded outputs forms the joint proposal $\mathbf q_t=(q_{1,t}^{\mathsf T},\ldots,q_{N_p,t}^{\mathsf T})^{\mathsf T}\in\mathbb R^{4N_p}$ (distinct from the active-only vector $\mathbf q^r\in\mathbb R^N$ in Sec.~\ref{sec:joint-optimization}), passed to the aggregator.

\subsection{Joint Feasibility-Aware Action Aggregation}

We design a learnable aggregator module to produce a roadmap transition from $\mathbf q_t$. Using the incidence set $\mathcal M_v$ defined above, let $\mathcal M_e=\mathcal M_v\cup\mathcal M_{v'}$ for a curved edge $e=(v,v')\in E_c$. This set contains primitives on $e$ and on edges sharing either endpoint, including straight, curved, and zero-action primitives. Set $\mathbf g_{v,t}=\mathbf x_{v,t}$, $\mathbf g_{e,t}=\operatorname{mid}(e;G_t)$, and $\mathcal M_r=\mathcal M_v$ for $r=v$ or $\mathcal M_e$ for $r=e$. A shared two-layer scoring MLP computes
\[
\ell_{ir,t}
=
\operatorname{MLP}_{\eta}\!\left(
\left[
\mathbf h_{i,t}^{(L)};
q_{i,t};
\operatorname{emb}(\beta_i);
U_{e_i};
\mathbf g_{r,t}
\right]
\right).
\]
Here $i\in\mathcal M_r$, and $\operatorname{emb}(\beta_i)$ is a learned motion-type embedding. Scores are normalized within each incidence set as $\alpha_{ir,t}=\exp(\ell_{ir,t})/\sum_{j\in\mathcal M_r}\exp(\ell_{jr,t})$. Each vertex proposal is $\widehat{\mathbf x}_{v,t}^{(i)}=T_i(\mathbf x_{v,t};\mathbf q^c_{i,t})$; $c_{i,t}$ is the active shape entry of $q_{i,t}$ and is zero for straight primitives. The weighted targets are
\begin{equation}
\begin{aligned}
\widetilde{\mathbf x}_{v,t+1}
&=\sum_{i\in\mathcal M_v}
\alpha_{iv,t}\widehat{\mathbf x}_{v,t}^{(i)},\\
\bar c_{e,t}
&=\sum_{i\in\mathcal M_e}
\alpha_{ie,t}c_{i,t}.
\end{aligned}
\label{eq:mappo-action-aggregator}
\end{equation}
Although $c_{i,t}=0$ for a straight primitive, its translation, rotation, type, utilization, and embedding still affect $\alpha_{ie,t}$; hence the edge-shape target uses the full endpoint neighborhood, while the common vertex target resolves shared-vertex conflicts.
The feasibility mask is evaluated during this weighted accumulation. Let $G_t(s)$ denote the roadmap reconstructed from the currently accumulated targets at execution fraction $s$. At each accumulation step, the aggregator admits a contribution only when $M_{\mathcal C}(G_t(s))=1$, i.e., when $G_t(s)\in\mathcal T_{\mathcal C}(G_0)$ and the involved displacements remain in $\mathcal B_v(G_t)$ while all affected curvature, vertex-chain, edge-length, tangent, and shared-endpoint constraints hold. Otherwise, the current contribution is truncated at the first feasibility boundary. Thus $\lambda_t=\max\{s\in[0,1]:M_{\mathcal C}(G_t(s))=1\}$ is generated within aggregation, and the feasible transition is $G_{t+1}=\mathcal A_{\eta,\mathcal C}(G_t,\mathbf q_t,\{\mathbf h_{i,t}^{(L)}\}_{i=1}^{N_p})$, where $\mathcal A_{\eta,\mathcal C}$ performs weight normalization, in-loop masking, truncation, and reconstruction in one forward pass. For the auxiliary aggregation loss, the targets in \eqref{eq:mappo-action-aggregator} are retained before in-loop truncation and compared with the realized transition:
\begin{equation}
\begin{aligned}
D_{v,t}
&=\left\|S_v^{-1}
\left(\widetilde{\mathbf x}_{v,t+1}-\mathbf x_{v,t+1}\right)\right\|_2^2,\\
D_{e,t}
&=\left[\frac{\bar c_{e,t}-c_{e,t}^{+}}{s_e}\right]^2.
\end{aligned}
\label{eq:mappo-aggregation-errors}
\end{equation}
Here $c_{e,t}^{+}$ is the realized shape change, $S_v$ and $s_e$ are the translation and shape normalization scales extracted from $S$ over $\mathcal M_v$ and $\mathcal M_e$, respectively, and $D_{v,t},D_{e,t}$ measure the normalized truncation discrepancies. Their mean is
\begin{equation}
D_t
=
\frac{\displaystyle\sum_v D_{v,t}+\sum_e D_{e,t}}
{\max\{1,N_{\mathrm{upd}}\}},
\label{eq:mappo-correction}
\end{equation}
where $N_{\mathrm{upd}}$ counts all vertices and curved edges receiving proposals. Over a $T$-step rollout, minimizing $\mathcal L_{\mathrm{agg}}(\eta)=T^{-1}\sum_{t=0}^{T-1}D_t$ encourages proposals requiring less truncation without differentiating through the boundary search.

\subsection{Roadmap Reward and Joint MAPPO Training}

This subsection completes the action-aggregation and policy-update block in Fig.~\ref{fig:mappo}. The returned roadmap $G_{t+1}$ is compared with $G_t$ by the interference evaluator, and the resulting transition reward is used together with the centralized critic to update the shared policy. Let
$E_t=\mathscr E(G_t;\boldsymbol\Lambda)$, and let $N_{\mathrm{ov}}(G)$ count the interference relations with a negative sampled clearance in either direction:
\begin{equation}
\begin{aligned}
N_{\mathrm{ov}}(G)
=
\sum_{\{i,j\}\in\mathcal E_I}
\mathbf 1\!\Big[
&\min_k\phi_{p_j}(X_{i,k})<0\\[-1mm]
&\lor\min_\ell\phi_{p_i}(X_{j,\ell})<0
\Big].
\end{aligned}
\label{eq:mappo-overlap-count}
\end{equation}
The immediate terms are $R_t^E=(E_t-E_{t+1})/(\varepsilon_E+E_t)$ and $R_t^O=[N_{\mathrm{ov}}(G_t)-N_{\mathrm{ov}}(G_{t+1})]/\max\{1,N_{\mathrm{ov}}(G_t)\}$, where $\varepsilon_E>0$ prevents division by zero. With best archived energy $E_t^\star$ before the transition, the archive term is $R_t^B=(E_t^\star-E_{t+1})/(\varepsilon_E+E_t^\star)$.
The total reward is
\begin{equation}
R_t
=
\lambda_E R_t^E
+
\lambda_O R_t^O
+
\lambda_B R_t^B
-
\lambda_{\mathrm M}D_t,
\label{eq:mappo-reward}
\end{equation}
where $\lambda_E,\lambda_O,\lambda_B,\lambda_{\mathrm M}>0$ are reward weights and the last term penalizes strongly truncated targets. Rewards and next observations use $G_{t+1}$, after which $E_{t+1}^\star=\min\{E_t^\star,E_{t+1}\}$.

Each transition maps $G_t$ to local observations, shared-policy actions, the aggregated feasible roadmap $G_{t+1}$, and its reward and error $D_t$. The centralized critic $V_\varphi(\mathbf s_t)$ uses the global state $\mathbf s_t=(G_t,\mathcal G_I,\boldsymbol\Lambda,E_t^\star)$, whereas the actor uses local observations. From the same rollout, MAPPO updates $\theta$ and $\varphi$ while $\eta$ minimizes $\mathcal L_{\mathrm{agg}}$, coupling all three parameter sets through the same feasible transition. This end-to-end loop learns from relational observations and primitive actions to conflict-aware aggregation and roadmap improvement, returning the lowest-energy archived roadmap.
\begin{table*}[t]
    \centering
    \scriptsize
    \caption{Roadmap-level interference metrics on the initial roadmap $G_0$ and the optimized roadmaps.}
    \label{tab:scenario-metrics}
    \renewcommand{\arraystretch}{0.9}
    \setlength{\tabcolsep}{3pt}
    \begin{tabular*}{\textwidth}{@{\extracolsep{\fill}}
        >{\centering\arraybackslash}p{0.9cm}
        >{\centering\arraybackslash}p{1.25cm}
        >{\centering\arraybackslash}p{1.85cm}
        *{5}{>{\centering\arraybackslash}p{1.65cm}}
        >{\centering\bfseries\arraybackslash}p{1.95cm}@{}}
        \toprule[1.2pt]
        \multirow[c]{2}{*}{\raisebox{-0.75\baselineskip}{\textbf{Map}}} &
        \multirow[c]{2}{*}{\raisebox{-0.75\baselineskip}{\textbf{Metrics}}} &
        \textbf{Initial Roadmap} &
        \multicolumn{6}{c}{\textbf{Method}} \\
        \cmidrule(lr){3-3}\cmidrule(lr){4-9}
        & & \textbf{$G_0$} &
        \textbf{ODRM}\cite{odrm} &
        \textbf{IMRO}\cite{rmg_interaction} &
        \textbf{CBLS}\cite{CellBasedLocalSearch} &
        \textbf{DSTS}\cite{DoubleSpineTabuSearch} &
        \textbf{JAO-TP} &
        \textbf{PRO-MAPPO} \\
        \midrule
        \multirow[c]{3}{*}{\tablemaplabel{map 0}}
        & $\mathscr{E}/\mathscr{E}_0\textcolor{blue}{\downarrow}$ & 1.0000 & 1.0972 & 0.9440 & 0.9683 & 0.9377 & 0.8907 & 0.7259 \\
        & $N_{\mathrm{ov}}\textcolor{blue}{\downarrow}$ & 96,263 & 106,148 & 94,314 & 98,182 & 94,973 & 89,419 & 84,368 \\
        & $\bar{n}_{\mathrm{ov}}\textcolor{blue}{\downarrow}$ & 20.51 & 21.08 & 20.43 & 20.48 & 20.23 & 20.04 & 19.83 \\
        \midrule
        \multirow[c]{3}{*}{\tablemaplabel{map 1}}
        & $\mathscr{E}/\mathscr{E}_0$ & 1.0000 & N/A & N/A & N/A & N/A & 0.9318 & 0.8832 \\
        & $N_{\mathrm{ov}}$ & 125 & N/A & N/A & N/A & N/A & 119 & 114 \\
        & $\bar{n}_{\mathrm{ov}}$ & 2.84 & N/A & N/A & N/A & N/A & 2.73 & 2.63 \\
        \midrule
        \multirow[c]{3}{*}{\tablemaplabel{map 2}}
        & $\mathscr{E}/\mathscr{E}_0$ & 1.0000 & N/A & N/A & N/A & N/A & 0.7651 & 0.6778 \\
        & $N_{\mathrm{ov}}$ & 7,898 & N/A & N/A & N/A & N/A & 6,422 & 6,014 \\
        & $\bar{n}_{\mathrm{ov}}$ & 8.08 & N/A & N/A & N/A & N/A & 6.61 & 6.36 \\
        \midrule
        \multirow[c]{3}{*}{\tablemaplabel{map 3}}
        & $\mathscr{E}/\mathscr{E}_0$ & 1.0000 & N/A & N/A & N/A & N/A & 0.7709 & 0.5868 \\
        & $N_{\mathrm{ov}}$ & 106,856 & N/A & N/A & N/A & N/A & 104,050 & 99,453 \\
        & $\bar{n}_{\mathrm{ov}}$ & 6.71 & N/A & N/A & N/A & N/A & 6.51 & 6.27 \\
        \bottomrule[1.2pt]
    \end{tabular*}
    \par\vspace{2pt}
    \par\centering\footnotesize N/A indicates that the optimized roadmap fails to satisfy the robot kinematic constraints.
\end{table*}

\section{Experimental Results}
\label{sec:evaluation}
Section~\ref{subsec:exp1} benchmarks JAO-TP and PRO-MAPPO against four baselines: ODRM~\cite{odrm} (sampled path-cost minimization), IMRO~\cite{rmg_interaction} (potential-field repulsion with manual post-processing), CBLS~\cite{CellBasedLocalSearch} (dynamic multicommodity guide-path design), and DSTS~\cite{DoubleSpineTabuSearch} (overhead flow-path optimization). Section~\ref{subsec:exp2} analyzes the quality--efficiency trade-off, while Sec.~\ref{sec:exp3} reports real-world warehouse deployments.
Map~0 is generated using the method in~\cite{rmg_gsrm} and is incompatible with non-omnidirectional motion constraints, so it serves solely for static metric benchmarking. Maps~1--3 are engineer-tuned industrial warehouse roadmaps deploying 4, 10, and 100 robots in lifelong experiments, respectively (Table~\ref{tab:map-statistics}). Optimization excludes station and charger segments on all maps. All robots have a $2.4\,\mathrm{m}\times1.1\,\mathrm{m}$ footprint, $1.1\,\mathrm{m/s}$ forward speed, $0.88\,\mathrm{m/s}$ reverse speed, $0.3\,\mathrm{m}$ minimum turning radius, and $0.55\,\mathrm{m/s}$ turning speed. Across maps~1--3, the same C++ coordination and scheduling engine runs on initial and optimized roadmaps with persistent deadlock detection and replanning. Both Python optimizers execute offline on an Intel Core i9-14900KF CPU, 32~GB RAM, and an NVIDIA RTX 5070 Ti GPU.
Table~\ref{tab:scenario-metrics} reports three static metrics: normalized interference energy $\mathscr{E}/\mathscr{E}_0$ ($\mathscr{E}_0=\mathscr{E}(G_0;\boldsymbol{\Lambda})$ in \eqref{eq:problem-interference}), overlap count $N_{\mathrm{ov}}$ in \eqref{eq:mappo-overlap-count}, and mean overlap degree $\bar{n}_{\mathrm{ov}}$ (average overlaps per primitive). Table~\ref{tab:task-performance} reports lifelong scheduling metrics: average task travel distance $\bar{L}_{\mathrm{task}}$ (m), deadlock rate $N_{\mathrm{dl}}$ (deadlocks/h), and throughput $N_{\mathrm{task}}$ (tasks/h).
\vspace{0.3cm}
\begin{table}[!htpb]
    \centering
    \scriptsize
    \caption{Statistics of the four tested roadmaps.}
    \label{tab:map-statistics}
    \renewcommand{\arraystretch}{1.1}
    \setlength{\tabcolsep}{10pt}
    \begin{tabular}{@{}c c c c c@{}}
        \toprule[1.0pt]
        \textbf{Map} & \textbf{Vertices} & \textbf{Edges} & \textbf{Stations} & \textbf{Chargers}\\
        \midrule
        \textbf{map 0} & 18,614 & 57,818 & 4,756 & 100\\
        \textbf{map 1} & 96 & 222 & 39 & 5\\
        \textbf{map 2} & 1,480 & 4,162 & 424 & 15 \\
        \textbf{map 3} & 24,857 & 63,757 & 4,806 & 100\\
        \bottomrule[1.0pt]
    \end{tabular}
\end{table}
\vspace{-0.3cm}

\subsection{Comparison of Quantitative Roadmap Metrics}
\label{subsec:exp1}
Table~\ref{tab:scenario-metrics} highlights the clear advantages of explicit interference modeling and feasibility-aware optimization. On map~0, ODRM worsens interference energy by 9.7\% and overlap count by 10.3\% because its shortest-path objective ignores spatial robot interactions; IMRO, CBLS, and DSTS yield only marginal energy reductions (3.2\%--6.2\%), with CBLS even slightly increasing $N_{\mathrm{ov}}$, due to indirect or flow-only conflict handling. By contrast, JAO-TP and PRO-MAPPO simultaneously improve all three metrics, cutting interference energy by 10.9\% and 27.4\% and overlap count by 7.1\% and 12.4\%, respectively. On the industrial roadmaps (maps~1--3), every baseline violates the non-omnidirectional kinematic constraints (\textit{N/A}), underscoring their limited applicability to real fleets, whereas both proposed solvers strictly guarantee kinematic feasibility up to 63,757 edges. Even over these already engineer-tuned roadmaps, PRO-MAPPO cuts interference energy by 11.7\%--41.3\% (peaking on the largest map~3), consistently surpassing JAO-TP (6.8\%--23.5\%), while reducing overlap count by up to 23.9\% and mean overlap degree by up to 21.3\% (on map~2).

\subsection{Solution Quality and Computational Efficiency}
\label{subsec:exp2}
\begin{figure}[!h]
    \centering
    \includegraphics[width=1.0\linewidth]{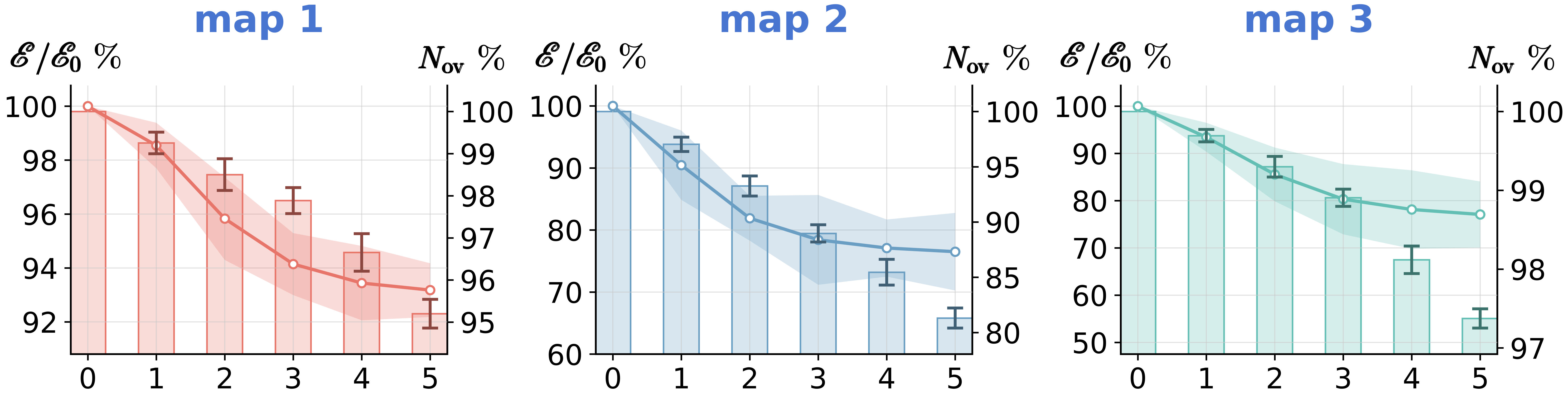}
    \caption{Iterative optimization progress of JAO-TP on maps 1--3 over iterations~0--5. Curves show $\mathscr{E}/\mathscr{E}_0$ and bars show $N_{\mathrm{ov}}$ as percentages of initial values, with shaded bands and error bars indicating variability across different action-bound settings.}
    \label{fig:math_iter}
\end{figure}

Fig.~\ref{fig:math_iter} and Table~\ref{tab:optimization-cost} demonstrate the complementary strengths of our two solvers. JAO-TP achieves steady, monotonic reductions in both $\mathscr{E}/\mathscr{E}_0$ and $N_{\mathrm{ov}}$ across all action bounds, converging within five iterations without oscillation. It also scales favorably: as edge count grows 287$\times$ from map~1 to map~3, runtime increases only 36$\times$ (0.8 to 29.1~min), suiting fast iterative engineering refinement. Conversely, since local linearization saturates earlier in tightly coupled large roadmaps, PRO-MAPPO invests more offline compute (12.3~min--8.6~h over 40--80 updates) for sustained graph-relational exploration, achieving an extra 4.9, 8.7, and 18.4 percentage-point drop in $\mathscr{E}/\mathscr{E}_0$ over JAO-TP on maps~1--3, respectively. Together, both solvers span a practical efficiency--quality spectrum for diverse operational budgets.

\begin{table}[!h]
    \centering
    \scriptsize
    \caption{Optimization iterations or policy updates on maps 1--3. Runtimes are reported in minutes.}
    \label{tab:optimization-cost}
    \renewcommand{\arraystretch}{1.1}
    \setlength{\tabcolsep}{3pt}
    \begin{tabular*}{\columnwidth}{@{\extracolsep{\fill}}c c c@{}}
        \toprule[1.0pt]
        \textbf{Map} &
        \makecell{\textbf{JAO-TP}\\\textbf{iterations (Runtime, min)}} &
        \makecell{\textbf{PRO-MAPPO}\\\textbf{policy updates (Runtime, min)}} \\
        \midrule
        \textbf{map 1} & 5~(0.8) & 40~(12.3) \\
        \textbf{map 2} & 5~(6.1) & 40~(61.0) \\
        \textbf{map 3} & 5~(29.1) & 80~(517.7) \\
        \bottomrule[1.0pt]
    \end{tabular*}
\end{table}

\section{Real-World Deployment in Warehouses}
\label{sec:exp3}
\begin{figure}[!b]
    \centering
    \vspace{4pt}
    \includegraphics[width=1.0\columnwidth]{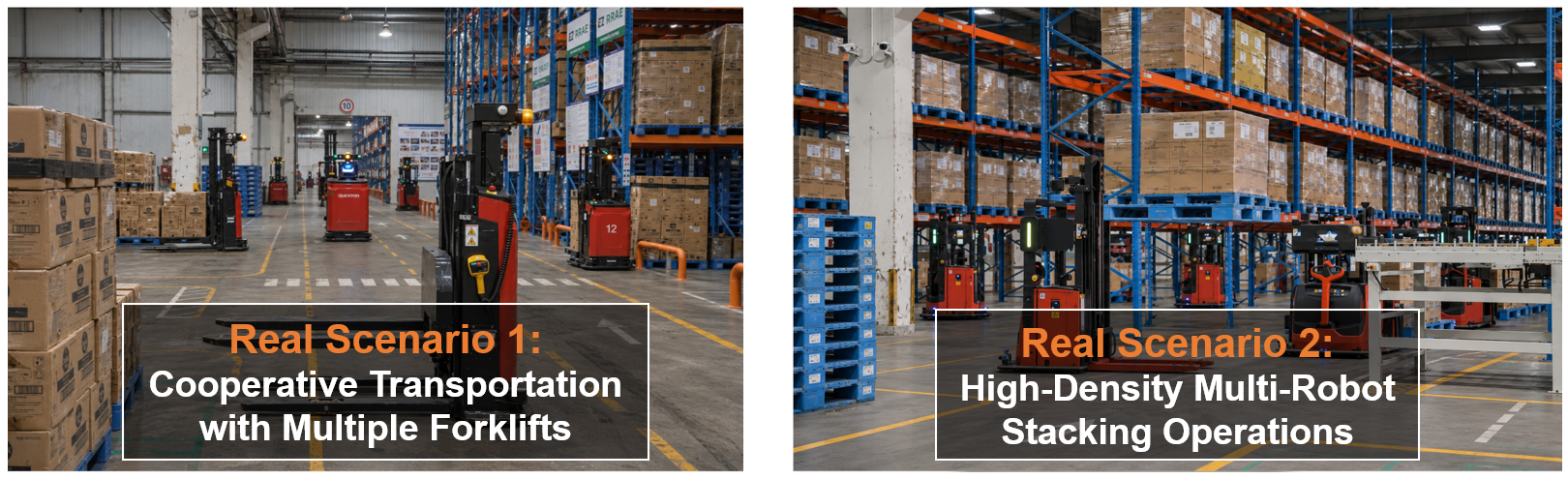}
    \caption{Typical real-world warehouse scenario where a high-density fleet of forklifts performs material transport and stacking over a predesigned roadmap.}
    \label{fig:deployment}
\end{figure}
\begin{figure}[!t]
    \centering
    \includegraphics[width=0.86\columnwidth]{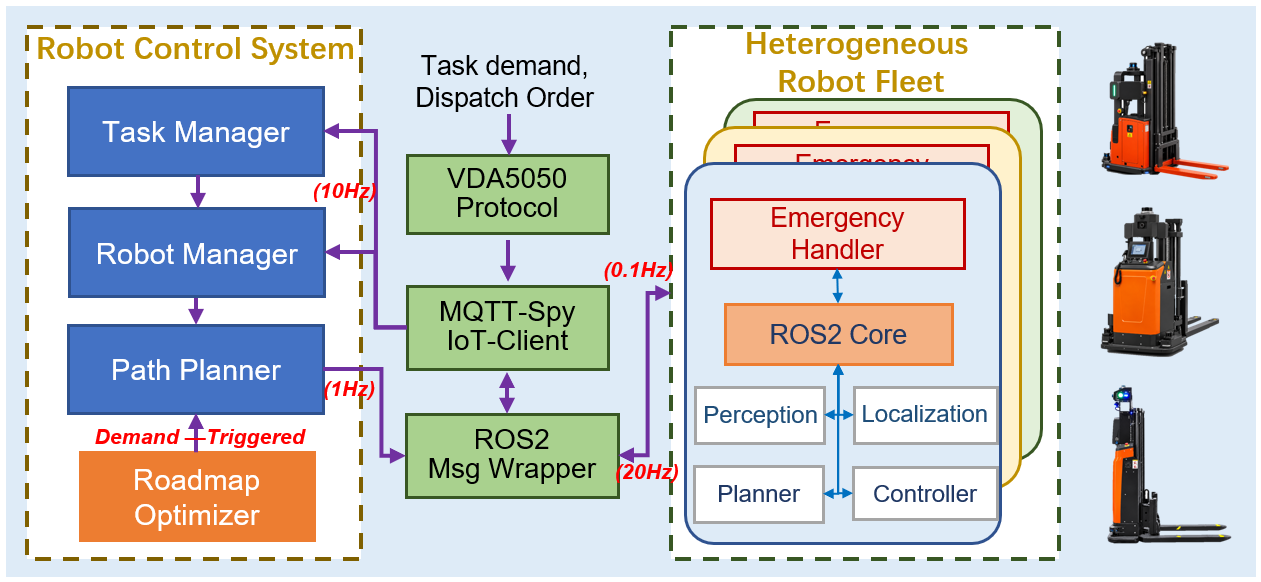}
    \caption{Overview of the centralized multi-robot scheduling architecture.}
    \label{fig:software}
    \vspace{2pt}
\end{figure}

We deploy the PRO-MAPPO-optimized roadmaps in lifelong scheduling exceeding 72~h across three industrial warehouse scenarios (maps~1--3 in Sec.~\ref{sec:evaluation}). Fig.~\ref{fig:deployment} depicts high-density operations where autonomous industrial forklifts execute cooperative material transport and stacking. The fleet is centrally dispatched by our industrial scheduling system (Fig.~\ref{fig:software}): the warehouse management system issues orders via VDA5050, while high-frequency fleet--scheduler exchange runs through a ROS2 bridge (ROS2 Msg Wrapper). Crucially, our optimizer integrates as an SDK module inside the robot control system (RCS), supporting rolling geometric refinement under evolving workloads without altering roadmap topology or existing planners. To isolate OD weighting, we compare w/ OD and w/o OD across two real-world task sets (task patterns~1 and~2) collected from distinct operational periods with different demand distributions $\boldsymbol{\Lambda}$. As shown in Table~\ref{tab:task-performance}, even over engineer-tuned $G_0$, both variants deliver substantial throughput gains across both task patterns, reaching up to 88.2\%, 91.5\%, and 66.0\% on maps~1--3, respectively. On the 100-robot warehouse (map~3), task travel distance and deadlock rate also drop by up to 45.3\% and 23.7\%, respectively, primarily because alleviating motion interference curtails congestion-induced detours and deadlock replanning. Compared with w/o OD on map~3, OD weighting yields an extra 8.7\% and 7.7\% reduction in travel distance and 2.7\% and 11.6\% throughput gain under task patterns~1 and~2, respectively, with only marginal deadlock-rate increases (1.3\% and 0.7\%). Thus, embedding OD demand aligns roadmap capacity with concentrated traffic corridors, maximizing fleet efficiency despite slightly higher local contention.

\begin{table}[!h]
    \centering
    \vspace{4pt}
    \scriptsize
    \caption{Multi-robot scheduling performance before and after roadmap optimization.}
    \label{tab:task-performance}
    \renewcommand{\arraystretch}{0.82}
    \setlength{\tabcolsep}{0.7pt}
    \begin{tabular*}{\columnwidth}{@{\extracolsep{\fill}}c c c c c c c c@{}}
        \toprule[1.0pt]
        \multirow[c]{2}{*}[-4pt]{\textbf{Map}} &
        \multirow[c]{2}{*}[-4pt]{\textbf{Metrics}} &
        \multicolumn{3}{c}{\textbf{Task pattern 1}} &
        \multicolumn{3}{c}{\textbf{Task pattern 2}} \\
        \cmidrule(lr){3-5}\cmidrule(lr){6-8}
        & & \textbf{Initial $G_0$} & \textbf{w/ OD} & \textbf{w/o OD}
          & \textbf{Initial $G_0$} & \textbf{w/ OD} & \textbf{w/o OD} \\
        \midrule
        \multirow[c]{3}{*}[-7pt]{\textbf{map 1}}
        & $\bar{L}_{\mathrm{task}}\textcolor{blue}{\downarrow}$ & 54.9 & \optcell{25.1} & \noodcell{27.4} & 27.2 & \optcell{20.9} & \noodcell{21.8} \\
        & $N_{\mathrm{dl}}\textcolor{blue}{\downarrow}$ & 54.4 & \optcell{41.9} & \noodcell{36.2} & 18.4 & \optcell{14.2} & \noodcell{15.0} \\
        & $N_{\mathrm{task}}\textcolor{blue}{\uparrow}$ & 60.4 & \optcell{113.7} & \noodcell{108.2} & 180.4 & \optcell{253.9} & \noodcell{252.1} \\
        \midrule
        \multirow[c]{3}{*}[-7pt]{\textbf{map 2}}
        & $\bar{L}_{\mathrm{task}}$ & 99.1 & \optcell{67.2} & \noodcell{70.5} & 62.2 & \optcell{52.9} & \noodcell{58.3} \\
        & $N_{\mathrm{dl}}$ & 180.4 & \optcell{121.1} & \noodcell{114.2} & 96.4 & \optcell{71.3} & \noodcell{74.2} \\
        & $N_{\mathrm{task}}$ & 108.2 & \optcell{207.2} & \noodcell{192.2} & 228.4 & \optcell{336.7} & \noodcell{312.8} \\
        \midrule
        \multirow[c]{3}{*}[-7pt]{\textbf{map 3}}
        & $\bar{L}_{\mathrm{task}}$ & 270.7 & \optcell{148.0} & \noodcell{162.1} & 147.3 & \optcell{92.8} & \noodcell{100.5} \\
        & $N_{\mathrm{dl}}$ & 1,950.3 & \optcell{1,506.8} & \noodcell{1,487.5} & 1,235.1 & \optcell{1,053.4} & \noodcell{1,045.8} \\
        & $N_{\mathrm{task}}$ & 420.0 & \optcell{697.2} & \noodcell{678.7} & 762.7 & \optcell{1,092.5} & \noodcell{978.8} \\
        \bottomrule[1.0pt]
    \end{tabular*}
\end{table}

\section{Conclusion}
\label{sec:conclusion}
This work presents a geometric optimization framework that jointly models inter-robot motion interference and varying OD demand for multi-robot roadmap networks. Two complementary offline solvers iteratively refine route geometry under strict topology and kinematic constraints, aligning roadmap capacity with concentrated traffic corridors to facilitate fleet coordination. Industrial warehouse deployments exceeding 72~h confirm substantial throughput gains and conflict reductions across distinct operational demand patterns. Future work will extend these constraint-preserving principles to automated roadmap generation for rapid multi-robot network design.

\bibliographystyle{IEEEtran}
\begingroup
\renewcommand{\footnotesize}{\fontsize{7pt}{7.8pt}\selectfont}
\bibliography{Bibliography}

@IEEEtranBSTCTL{IEEEexample:BSTcontrol,
    CTLuse_article_number = "yes",
    CTLuse_paper = "yes",
    CTLuse_forced_etal = "no",
    CTLmax_names_forced_etal = "50",
    CTLnames_show_etal = "50",
    CTLuse_alt_spacing = "yes",
    CTLalt_stretch_factor = "4",
    CTLdash_repeated_names = "yes",
    CTLname_format_string = "{f.~}{vv~}{ll}{, jj}",
    CTLname_latex_cmd = "",
    CTLname_url_prefix = "[Online]. Available:"
 }

@article{pratissoli2024traffic,
  author  = {Pratissoli, Federico and Brugioni, Riccardo and Battilani, Nicola and Sabattini, Lorenzo},
  title   = {Hierarchical Traffic Management of Multi-{AGV} Systems With Deadlock Prevention Applied to Industrial Environments},
  journal = {IEEE Trans. Autom. Sci. Eng.},
  year    = {2024},
  volume  = {21},
  number  = {3},
  pages   = {3155--3169},
  doi     = {10.1109/TASE.2023.3276233}
}

@article{han2026shuttle,
  author  = {Han, Xingyao and Liu, Zhe and Xu, Jieshi and Tan, Yuhong and Wang, Hesheng},
  title   = {Effective and Scalable Path Planning and Motion Coordination for Four-Way Shuttle Vehicles in Storage/Retrieval Systems},
  journal = {IEEE Trans. Autom. Sci. Eng.},
  year    = {2026},
  volume  = {23},
  pages   = {306--316},
  doi     = {10.1109/TASE.2025.3638432}
}

@inproceedings{layout,
  author    = "Yulun Zhang and Matthew C. Fontaine and Varun Bhatt and Stefanos Nikolaidis and Jiaoyang Li",
  title     = "Multi-Robot Coordination and Layout Design for Automated Warehousing",
  booktitle = "Proc. 32nd Int. Joint Conf. Artif. Intell. (IJCAI)",
  pages     = "5503--5511",
  year      = "2023",
  doi       = "10.24963/ijcai.2023/611",
}

@inproceedings{rmg_acprm,
  author    = {Arias, Felipe Felix and Ichter, Brian and Faust, Aleksandra and Amato, Nancy M.},
  title     = {Avoidance Critical Probabilistic Roadmaps for Motion Planning in Dynamic Environments},
  booktitle = {Proc. IEEE Int. Conf. Robot. Autom. (ICRA)},
  pages     = {10264--10270},
  year      = {2021},
  doi       = {10.1109/ICRA48506.2021.9560974}
}

@inproceedings{rmg_ctrm,
  author    = {Okumura, Keisuke and Yonetani, Ryo and Nishimura, Mai and Kanezaki, Asako},
  title     = {{CTRMs}: Learning to Construct Cooperative Timed Roadmaps for Multi-Agent Path Planning in Continuous Spaces},
  booktitle = {Proc. Int. Conf. Autonomous Agents and Multiagent Systems (AAMAS)},
  pages     = {972--981},
  year      = {2022},
  doi       = {10.65109/uebb2736}
}

@inproceedings{rmg_gsrm,
  author    = {Henkel, Christian and Toussaint, Marc and H{\"o}nig, Wolfgang},
  title     = {{GSRM}: Building Roadmaps for Query-Efficient and Near-Optimal Path Planning Using a Reaction Diffusion System},
  booktitle = {Proc. IEEE/RSJ Int. Conf. Intell. Robots Syst. (IROS)},
  pages     = {10694--10701},
  year      = {2024},
  doi       = {10.1109/IROS58592.2024.10801293}
}

@inproceedings{odrm,
  author    = {Henkel, Christian and Toussaint, Marc},
  title     = {Optimized Directed Roadmap Graph for Multi-Agent Path Finding Using Stochastic Gradient Descent},
  booktitle = {Proc. 35th ACM/SIGAPP Symp. Applied Computing (SAC)},
  pages     = {776--783},
  year      = {2020},
  doi       = {10.1145/3341105.3373916}
}

@inproceedings{rmg_iros2014,
  author    = {Digani, Valerio and Sabattini, Lorenzo and Secchi, Cristian and Fantuzzi, Cesare},
  title     = {An automatic approach for the generation of the roadmap for multi-{AGV} systems in an industrial environment},
  booktitle = {Proc. IEEE/RSJ Int. Conf. Intell. Robots Syst. (IROS)},
  pages     = {1736--1741},
  year      = {2014},
  doi       = {10.1109/IROS.2014.6942789}
}

@inproceedings{rmg_itsc2021,
  author    = {Stenzel, Jonas and L{\"u}nsch, Dennis and Schmitz, Lea},
  title     = {Automated topology creation for global path planning of large {AGV} fleets},
  booktitle = {Proc. IEEE Intell. Transp. Syst. Conf. (ITSC)},
  pages     = {3373--3380},
  year      = {2021},
  doi       = {10.1109/ITSC48978.2021.9565035}
}

@inproceedings{rmg_voronoi2023,
  author    = {Aryadi, Hanif A. and Bezerra, Ranulfo and Ohno, Kazunori and Gunji, Kenta and
               Kojima, Shotaro and Kuwahara, Masao and Okada, Yoshito and Konyo, Masashi and
               Tadokoro, Satoshi},
  title     = {Redundant Voronoi Roadmap Graph Using Imaginary Obstacles for Multi-Robot Path Planning},
  booktitle = {Proc. IEEE Int. Conf. Syst. Man, Cybern. (SMC)},
  pages     = {1772--1779},
  year      = {2023},
  doi       = {10.1109/SMC53992.2023.10393983}
}

@article{rmg_tase2024,
  author  = {{\v Z}u{\v z}ek, Tena and Vrabi{\v c}, Rok and Zde{\v s}ar, Andrej and
             {\v S}kulj, Ga{\v s}per and Banfi, Igor and Bo{\v s}nak, Matev{\v z} and
             Zaletelj, Viktor and Klan{\v c}ar, Gregor},
  title   = {Simulation-Based Approach for Automatic Roadmap Design in Multi-{AGV} Systems},
  journal = {IEEE Trans. Autom. Sci. Eng.},
  volume  = {21},
  number  = {4},
  pages   = {6190--6201},
  year    = {2024},
  doi     = {10.1109/TASE.2023.3323099}
}

@misc{rmg_continuous,
  author        = {R{\"u}dt, Marvin and Enke, Constantin and Furmans, Kai},
  title         = {Continuous-Space Roadmap Generation for Mobile Robot Fleets with Distance Constraints and Geometry-Aware Discretization},
  year          = {2026},
  howpublished  = {arXiv:2511.07175v2},
  note          = {Accepted for publication at the 31st IEEE Int. Conf. Emerging Technol. Factory Autom. (ETFA)},
  eprint        = {2511.07175v2},
  archiveprefix = {arXiv},
  primaryclass  = {cs.RO},
  doi           = {10.48550/arXiv.2511.07175}
}

@inproceedings{rmg_armo,
  author    = {Kleiner, Alexander and Sun, Dali and Meyer-Delius, Daniel},
  title     = {{ARMO}: Adaptive road map optimization for large robot teams},
  booktitle = {Proc. IEEE/RSJ Int. Conf. Intell. Robots Syst. (IROS)},
  pages     = {3276--3282},
  year      = {2011},
  doi       = {10.1109/IROS.2011.6094734}
}

@inproceedings{rmg_interaction,
  author    = {Weindel, S{\"o}ren and Wilch, Jan and K{\"o}gel, Christoph and Xiao, Kevin and Vogel-Heuser, Birgit},
  title     = {Interaction-Minimizing Roadmap Optimization for High-Density Multi-Agent Path Finding},
  booktitle = {Proc. IEEE Int. Conf. Autom. Sci. Eng. (CASE)},
  pages     = {16--23},
  year      = {2025},
  doi       = {10.1109/CASE58245.2025.11163822}
}

@inproceedings{zhang2024guidance,
  author    = {Zhang, Yulun and Jiang, He and Bhatt, Varun and Nikolaidis, Stefanos and Li, Jiaoyang},
  title     = {Guidance Graph Optimization for Lifelong Multi-Agent Path Finding},
  booktitle = {Proc. 33rd Int. Joint Conf. Artif. Intell. (IJCAI)},
  pages     = {311--320},
  year      = {2024},
  doi       = {10.24963/ijcai.2024/35}
}

@inproceedings{lowe2017maddpg,
  author    = {Lowe, Ryan and Wu, Yi and Tamar, Aviv and Harb, Jean and Abbeel, Pieter and Mordatch, Igor},
  title     = {Multi-Agent Actor-Critic for Mixed Cooperative-Competitive Environments},
  booktitle = {Advances in Neural Information Processing Systems},
  volume    = {30},
  pages     = {6379--6390},
  year      = {2017}
}

@inproceedings{jiang2020dgn,
  author    = {Jiang, Jiechuan and Dun, Chen and Huang, Tiejun and Lu, Zongqing},
  title     = {Graph Convolutional Reinforcement Learning},
  booktitle = {Proc. Int. Conf. Learn. Represent. (ICLR)},
  year      = {2020},
}

@inproceedings{yu2022mappo,
  author    = {Yu, Chao and Velu, Akash and Vinitsky, Eugene and Gao, Jiaxuan and Wang, Yu and Bayen, Alexandre and Wu, Yi},
  title     = {The Surprising Effectiveness of {PPO} in Cooperative Multi-Agent Games},
  booktitle = {Advances in Neural Information Processing Systems},
  volume    = {35},
  pages     = {24611--24624},
  year      = {2022},
  doi       = {10.52202/068431-1787}
}

@inproceedings{ratliff2009chomp,
  author    = {Ratliff, Nathan and Zucker, Matt and Bagnell, J. Andrew and Srinivasa, Siddhartha},
  title     = {{CHOMP}: Gradient Optimization Techniques for Efficient Motion Planning},
  booktitle = {Proc. IEEE Int. Conf. Robot. Autom. (ICRA)},
  pages     = {489--494},
  year      = {2009},
  doi       = {10.1109/ROBOT.2009.5152817}
}

@article{pearl1982semiadmissible,
  author  = {Pearl, Judea and Kim, Jin H.},
  title   = {Studies in Semi-Admissible Heuristics},
  journal = {IEEE Trans. Pattern Anal. Mach. Intell.},
  volume  = {4},
  number  = {4},
  pages   = {392--399},
  year    = {1982},
  doi     = {10.1109/TPAMI.1982.4767270}
}

@article{brandes2008variants,
  author  = {Brandes, Ulrik},
  title   = {On Variants of Shortest-Path Betweenness Centrality and Their Generic Computation},
  journal = {Social Networks},
  volume  = {30},
  number  = {2},
  pages   = {136--145},
  year    = {2008},
  doi     = {10.1016/j.socnet.2007.11.001}
}

@article{CellBasedLocalSearch,
  author  = {Nishi, Tatsushi and Akiyama, Shuhei
             and Higashi, Toshimitsu and Kumagai, Kenji},
  title   = {Cell-Based Local Search Heuristics for Guide
             Path Design of Automated Guided Vehicle Systems
             With Dynamic Multicommodity Flow},
  journal = {IEEE Trans. Autom. Sci. Eng.},
  year    = {2020},
  volume  = {17},
  number  = {2},
  pages   = {966--980},
  doi     = {10.1109/TASE.2019.2952920}
}

@article{DoubleSpineTabuSearch,
  author  = {Khuu, Nguyen Huu Loc and Truong, Thuy Duy
             and Le, Quoc Dien and Vu, Tran Thanh Cong
             and Tran, Hoa Binh and Vo, Tuong Quan},
  title   = {A Study on Optimizing the Double-Spine Type
             Flow Path Design for the Overhead Transportation
             System Using Tabu Search Algorithm},
  journal = {Intelligent Automation \& Soft Computing},
  year    = {2024},
  volume  = {39},
  number  = {2},
  pages   = {255--279},
  doi     = {10.32604/iasc.2024.043854}
}
\endgroup

\end{document}